\def\arxivVersion{1}
\def\includeSupplementInMain{1}
\documentclass[10pt,twocolumn,letterpaper]{article}

\ifdefined\arxivVersion
    \usepackage[pagenumbers]{wacv} % Page-numbered archival version for arXiv
\else
    \usepackage{wacv}              % CAMERA-READY version
\fi

\usepackage{stfloats}
\usepackage{placeins}

\newcommand{\revcolor}{black}
\DeclareRobustCommand{\rev}[1]{\textcolor{\revcolor}{#1}}

\ifdefined\includeSupplementInMain
    \DeclareRobustCommand{\externalcref}[1]{\cref{#1}}
    \DeclareRobustCommand{\externalref}[1]{\ref{#1}}
\else
    \DeclareRobustCommand{\externalcref}[1]{\cref*{#1}}
    \DeclareRobustCommand{\externalref}[1]{\ref*{#1}}
\fi

\usepackage[accsupp]{axessibility} % Improves PDF readability for assistive technologies
\usepackage{xr-hyper}

\definecolor{wacvblue}{rgb}{0.21,0.49,0.74}
\usepackage[pagebackref,breaklinks,colorlinks,allcolors=wacvblue]{hyperref}
\ifdefined\includeSupplementInMain\else
    \AtBeginDocument{\IfFileExists{00245_supp.aux}{\externaldocument[][nocite]{00245_supp}}{}}
\fi

\def\wacvPaperID{245} % *** Enter the WACV Paper ID here
\def\confName{WACV}
\def\confYear{2027}

\title{AGORA: Actor-centric Graph Organization for Relational Activities}

\author{Lea Zancani \qquad Astrid Sabourin \qquad Bertrand Luvison\\
Universit\'e Paris-Saclay, CEA, List, F-91120, Palaiseau, France\\
{\tt\small \{lea.zancani, astrid.sabourin, bertrand.luvison\}@cea.fr}
}

\begin{document}
\maketitle

\begin{abstract}
Group activity detection requires recognizing collective activities in crowded social scenes, where different actors can provide different visual evidence for the same interaction. 
While existing methods typically aggregate actor evidence into a scene- or group-level representation before the final decision, we propose AGORA, an Actor-centric Graph Organization for Relational Activities framework that keeps group reasoning grounded in each actor's point of view. 
Using foundation-model features, AGORA lets every detected person generate actor-conditioned hypotheses over candidate members and relational activities. 
Each hypothesis then induces a candidate graph, where a geometry-biased graph transformer refines membership by injecting relative person-box geometry into attention between candidate members. 
Finally, an actor-hypothesis consensus module merges multiple views from different actor perspectives, preserving correct groups that may be visible from only a subset of actors. 
Experiments on Caf\'e and NVI-DET show that AGORA achieves state-of-the-art performance on both datasets. Code is available at \href{https://github.com/CEA-LIST/AGORA}{https://github.com/CEA-LIST/AGORA}.
\end{abstract}

\begin{figure}[t]
    \centering
    \includegraphics[width=\linewidth]{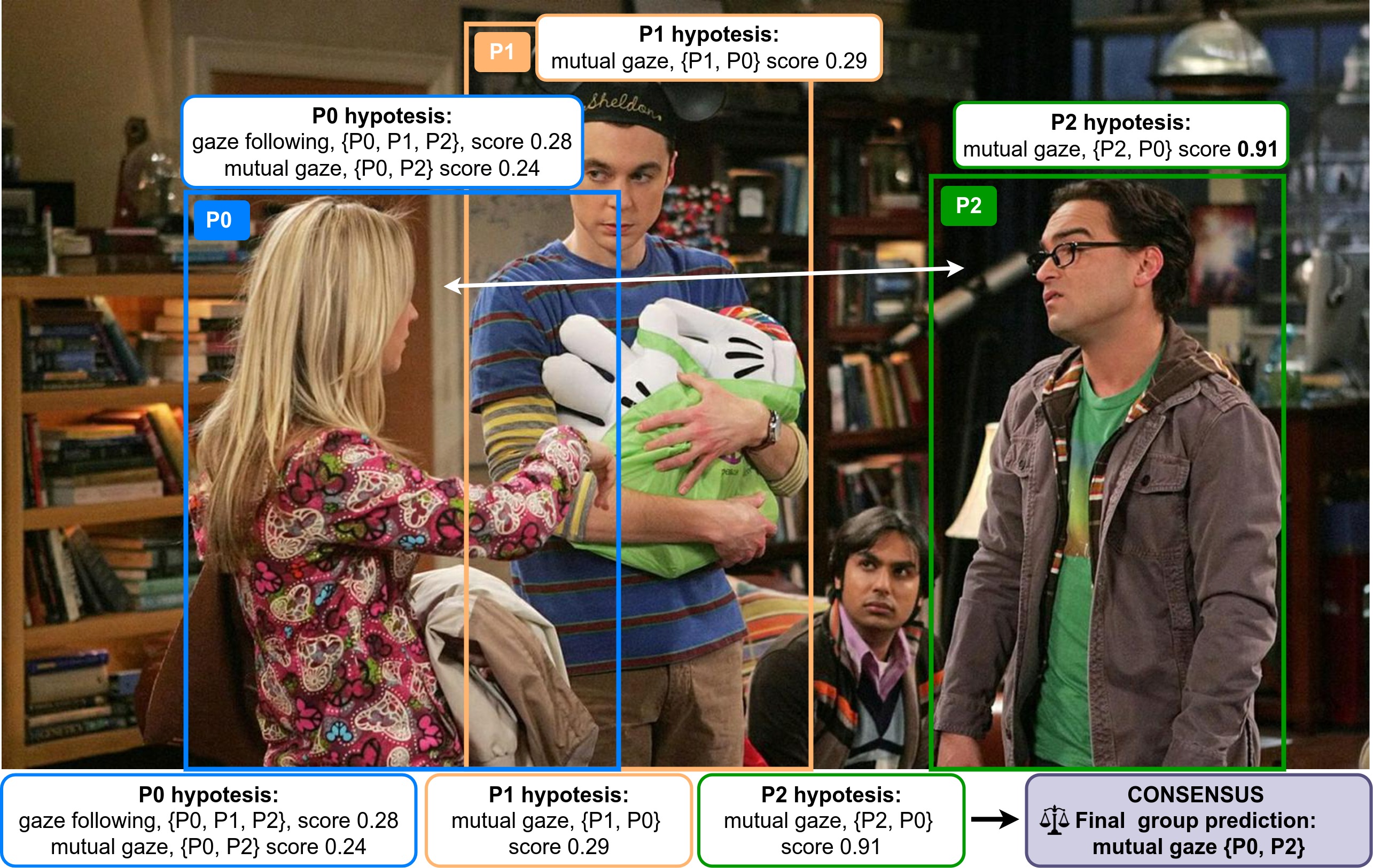}
    \caption{\textbf{Actor-conditioned evidence is asymmetric.}
    \rev{In this NVI-DET~\cite{NVIDEHR} example, the arrow marks the ground-truth \textit{mutual gaze} relation. Since P0 is turned away, P2 provides stronger visual evidence; AGORA preserves actor-conditioned hypotheses, allowing members with stronger evidence to recover correct predictions before consensus.}}
    \label{fig:teaser}
\end{figure}

\section{Introduction}
\label{sec:introduction}

Group activity detection combines people detection, action recognition, and relational reasoning: in crowded social scenes, a model must infer interacting actors, their activity, and nearby outliers. 
This is challenging because group evidence is distributed across people, depends on spatial configuration, and may involve subtle cues such as gaze, orientation, or distance, making purely scene-level representations insufficient.
Prior work addresses these challenges with graph neural networks~\cite{ARG} and transformer-based architectures~\cite{HGC,PracticalGAD}. 
More recently, ProGraD~\cite{ProGraD} showed that DINO features can support group activity assessment, but adapts them through learnable prompts. 
This trend is consistent with the broader use of foundation-model features in related human behavior tasks, including human-object interaction detection~\cite{SLHOI,GroupHOI} and gaze following~\cite{GazeLLE}. \rev{Frozen backbones are particularly attractive compared with conventional CNN-based GAD pipelines~\cite{PABU, PracticalGAD}: they reduce training cost by avoiding expensive end-to-end backbone updates and limit overfitting on small social-scene benchmarks.}

Architectural progress alone does not resolve a key modeling issue: social evidence is actor-dependent. 
Relations such as \textit{looking at} or \textit{talking to} another person can be visible from one actor and ambiguous from another when people are distant, occluded, or turned away~\cite{NVIDEHR,PABU}, as shown in Fig.~\ref{fig:teaser}. 
Kim et al.~\cite{PABU} exploit body-part and pose cues, but still merge evidence into a final group representation. 
Similarly, prompt-based foundation-model approaches~\cite{ProGraD} adapt strong visual features, yet predict groups from shared prompts and \rev{scene-level fixed group-token budgets} rather than preserving multiple actor-specific viewpoints until the final decision. 
This person-centric information can be decisive for actions like \textit{fighting}, where one actor may expose a raised hand or angry expression while another is occluded.
Based on this observation, we propose AGORA, an Actor-centric Graph Organization for Relational Activities framework. AGORA extracts actor-specific foundation features and generates hypotheses conditioned on each detected person, without prompt tuning, auxiliary pose extraction, \rev{or a fixed number of groups per image}. 
Each actor predicts a candidate group from its own perspective. A geometry-biased graph transformer refines membership with relative person-box geometry, and actor-hypothesis consensus merges compatible hypotheses into compact scene-level group detections.

\noindent To summarize, our main contributions are:
\begin{itemize}
    \item We introduce an \textbf{actor-centric} framework for group activity detection \textbf{that lets each actor generate its own group hypothesis} from foundation-model features, without learnable prompt tuning, auxiliary pose extraction, \rev{or a predefined number of groups per image}.
    \item We propose a \textbf{geometry-biased graph transformer} that refines actor-conditioned hypotheses by explicitly modeling relations among candidate group members.
    \item We design an \textbf{actor-hypothesis consensus module} that merges multiple actor-specific views into coherent group detections.
\end{itemize}

AGORA achieves state-of-the-art results on Caf\'e and NVI-DET, improving group formation and fine-grained relational activity recognition.

\section{Related Work}
\label{sec:related-work}

\subsection{Fine-Grained and Scene-Level Analysis}
Human behavior analysis spans fine-grained cues such as gaze~\cite{GazeFollow,GazeLLE}, face~\cite{RetinaFace}, pose and gesture understanding~\cite{OpenPose}, as well as scene-level tasks such as action recognition~\cite{SlowFast}, human-object interaction detection~\cite{QPIC,GENVLKT,SLHOI}, and group activity recognition. Recent social-scene benchmarks increasingly require both levels at once. Wei et al.~\cite{NVIDEHR} introduce NVI-DET to study subtle nonverbal relations between people while localizing the actors involved, whereas Caf\'e studies practical group activity detection in crowded scenes with multiple groups and outliers~\cite{PracticalGAD}. Together, they highlight the central difficulty addressed in this work: group-level decisions depend on subtle actor-level evidence, but these cues must be interpreted in the context of the surrounding scene.

\subsection{Group Activity Detection}
Group activity detection (GAD) aims to identify the members of each interacting group and classify its activity. Earlier methods model relations with actor graphs~\cite{ARG}, learned group assignments~\cite{JointSocialGroups,JRDBAct}, or transformer-based interaction modules~\cite{HGC}. Practical GAD extends this line to crowded scenes with an unknown number of groups and explicit outlier handling~\cite{PracticalGAD}, while recent dynamic group detection uses temporal graph optimization and vision-language features on datasets including Caf\'e~\cite{DynamicGroupDetection}. These approaches show the value of relational structure, but commonly aggregate evidence before the final group-level prediction.

Complementary work emphasizes actor-level evidence for fine-grained social interactions. Wei et al.~\cite{NVIDEHR} and Kim et al.~\cite{PABU} show that person-centric cues are crucial for distant or subtle relations, such as looking at or talking to another person. 
\rev{These methods rely on CNN backbones~\cite{NVIDEHR,PABU,PracticalGAD}; Kim et al.~\cite{PABU} further inject body-part cues from an external pose model.} However, recent foundation models already provide strong, localized visual features, raising the question of whether an auxiliary pose model is still necessary. This direction is supported by related human-centric tasks, where foundation features are used directly for gaze target estimation~\cite{GazeLLE,DINOv2}, group-aware interaction detection~\cite{GroupHOI}, and human-object interaction detection~\cite{SLHOI}.
GroupHOI incorporates VLM features~\cite{GroupHOI}, and ProGraD uses DINO features for group activity assessment but requires learnable prompts to adapt them~\cite{ProGraD}. In contrast, AGORA uses foundation-model features directly inside actor-conditioned relational reasoning, without prompt tuning or auxiliary pose estimation, and keeps hypotheses actor-conditioned until consensus so multiple viewpoints can contribute to the same group decision.

\subsection{Graph Transformers}
While GNNs update nodes by aggregating information from graph neighbors and have been widely used for group activity reasoning~\cite{GilmerMPNN,ARG,STABGCN,DynamicGroupDetection}, graph transformers operate on graph-structured data at the self-attention level. They let nodes attend to one another while injecting structure through connectivity, positional encodings, edge types, or relation biases~\cite{GraphTransformer,Graphormer,GraphGPS}. This makes long-range comparison more direct than repeated local message passing and allows structural information to modulate attention scores. Unlike conventional actor graphs, AGORA does not directly represent people as graph nodes: for each actor-conditioned group query, nodes represent candidate membership hypotheses whose interactions are modulated by candidate-candidate geometry.

\section{Method}
\label{sec:method}

Given an image $I$ and a set of detected people $\mathcal{P}=\{(b_i,s_i)\}_{i=1}^{P}$, where $b_i$ is a normalized person box and $s_i$ is its confidence, AGORA predicts individual actions and relational group activities. A group prediction is defined by a member set $\mathcal{G}\subseteq\mathcal{P}$ and an activity label $y$.

\begin{figure*}[t]
    \centering
    \includegraphics[width=\textwidth]{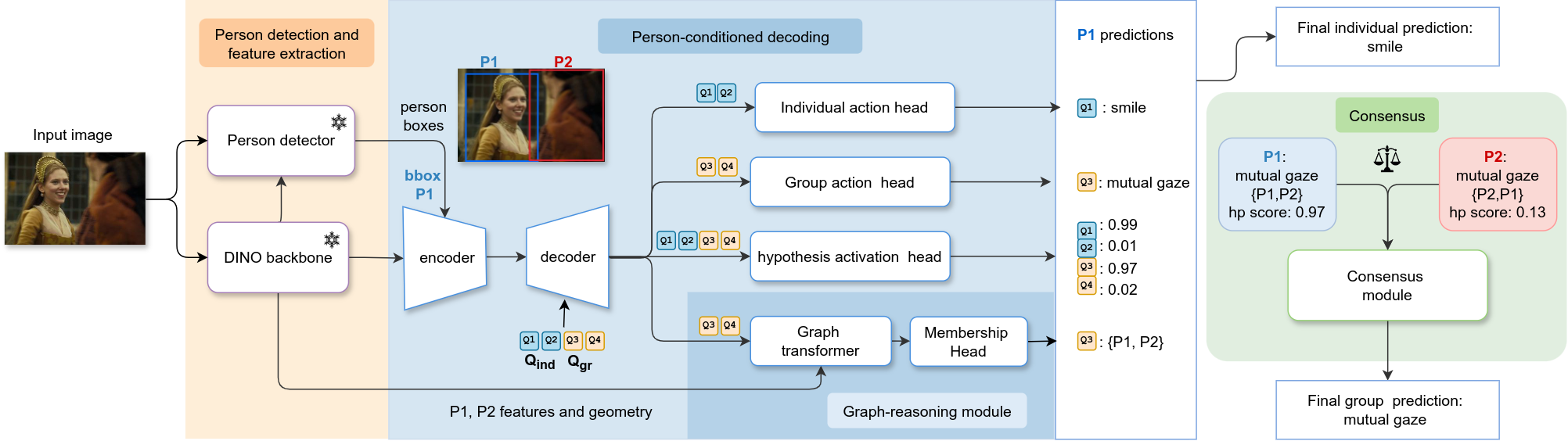}
    \caption{Overview of AGORA. Given person boxes and dense image features, AGORA conditions decoding on each actor, refines group membership with geometry-biased graph reasoning, and merges compatible actor-conditioned hypotheses by consensus.}
    \label{fig:agora-overview}
\end{figure*}

\subsection{Overview}
\label{sec:method-overview}

AGORA is an actor-centric framework whose full pipeline is illustrated in \cref{fig:agora-overview}. 
For each source actor $a\in\mathcal{P}$, the model forms actor-conditioned hypotheses $(a,\mathcal{G},y)$, where $\mathcal{G}$ is a candidate group containing $a$ and $y$ is its activity. 
Instead of collapsing all people into a single scene representation, AGORA lets every actor propose hypotheses from its own visual evidence and delays merging them until the final consensus stage.

The pipeline has four stages. First, AGORA extracts dense image features and detects person boxes with a detector based on the same visual backbone. Second, for each source actor, an actor-conditioned encoder-decoder produces queries that are processed by dedicated heads for individual actions, group activities, and hypothesis activation. Third, for each actor-conditioned group query, a geometry-biased graph transformer refines membership over the detected people by letting candidate membership hypotheses interact. Finally, the consensus module merges compatible hypotheses proposed by different actors, combining their scores into final individual predictions and compact scene-level group detections.

\subsection{Person-Conditioned Decoding}
\label{sec:person-conditioned-decoding}

After feature extraction by the foundation model, the shared image representation is transformed into actor-specific predictions. Let $F\in\mathbb{R}^{H\times W\times d}$ be the dense feature map extracted by the frozen DINO backbone. For every detected actor $i$, we build a binary spatial map $M_i\in\{0,1\}^{H\times W}$ by rasterizing its detected box onto the feature grid. We then add a learned actor embedding inside this spatial support, producing actor-conditioned features
\begin{equation}
    F_i = \operatorname{Proj}(F) + M_i e_{\mathrm{actor}} + E_{\mathrm{pos}}
\end{equation}
where $E_{\mathrm{pos}}$ is a two-dimensional positional encoding. This conditioning makes the same image produce a different feature representation for each actor, allowing the decoder to reason from the perspective of the selected person.

The actor-conditioned features are processed by a transformer encoder and decoded with a fixed set of learned queries. As shown in \cref{fig:agora-overview}, the decoder output is partitioned into individual queries $Q_{\mathrm{ind}}$ and group queries $Q_{\mathrm{gr}}$. 
Individual queries are passed to an \textit{individual action head} and directly predict actor-level labels, such as facial expression or posture. 
Group queries represent possible relational events involving the source actor. They are passed to a \textit{group action head}, \rev{which predicts group-class probabilities $\pi_q$ for each query $q\in Q_{\mathrm{gr}}$}, and then sent to the graph transformer and membership head, which estimate the group membership of the hypothesized group.
Thus, group queries are optimized jointly for relational activity recognition and membership prediction.

At training time, query predictions are assigned to the actor-conditioned ground-truth labels with DETR-style bipartite matching. For each source actor, let $\mathcal{T}_{h}$ be the set of targets for head $h\in\{\mathrm{ind},\mathrm{gr}\}$ and let $\hat{\sigma}$ be the Hungarian assignment from targets to queries. Each action head is supervised only on matched pairs:
\begin{equation}
    \mathcal{L}_{\mathrm{cls}}^{h}
    =
    \frac{1}{|\mathcal{T}_{h}|}
    \sum_{t\in\mathcal{T}_{h}}
    \operatorname{CE}\!\left(
        p^{h}_{\hat{\sigma}(t)}, y_t
    \right)
\end{equation}
where $y_t$ is the ground-truth action label and $p^{h}_{\hat{\sigma}(t)}$ is produced by the individual head for individual labels or the group head for relational group labels. Empty target sets contribute zero loss. Unmatched queries are not assigned to an explicit ``none'' action class.
Instead, the \textit{hypothesis activation head} is applied to both individual and group queries and \rev{predicts an activation logit $a_q$ indicating whether query $q$ corresponds to an active hypothesis or an inactive one}. It therefore fulfills the role of the ``none'' category while also providing the confidence used at inference time. We supervise both matched and unmatched queries with a binary target $u_q=1$ if $q\in\hat{\sigma}(\mathcal{T}_{\mathrm{ind}}\cup\mathcal{T}_{\mathrm{gr}})$ and $u_q=0$ otherwise, and optimize a weighted binary cross-entropy over all queries:
\begin{equation}
    \mathcal{L}_{\mathrm{act}}
    =
    \frac{1}{|\mathcal{Q}|}
    \sum_{q\in\mathcal{Q}}
    \operatorname{BCEWithLogits}(a_q, u_q)
\end{equation}
where $a_q$ is the activation logit. In practice, inactive queries are down-weighted to account for the large number of unmatched queries. The decoding loss is $\mathcal{L}_{\mathrm{dec}}=\lambda_{\mathrm{cls}}(\mathcal{L}_{\mathrm{cls}}^{\mathrm{ind}}+\mathcal{L}_{\mathrm{cls}}^{\mathrm{gr}})+\lambda_{\mathrm{act}}\mathcal{L}_{\mathrm{act}}$, with separate activation weights for individual and group queries in our implementation.

This design keeps action class predictions actor-specific and differs from group-level tokens, where a single group proposal predicts both its members and activity.

\subsection{Graph Transformer for Group Reasoning}
\label{sec:graph-transformer-group-reasoning}

The group-reasoning module estimates which people belong to each actor-conditioned group hypothesis. 
For a fixed source actor $a$ and decoded group query $q$, AGORA instantiates this hypothesis as a graph over candidate members.
\rev{We use a single ordered pair-geometry encoding for any two people $u$ and $v$:}
\begin{equation}
    \label{eq:pair-geometry}
    \begin{aligned}
    r(u,v)=
    [&\Delta x,\Delta y,\rho,\log(w_v/w_u),\log(h_v/h_u),\\
    &\log(A_v/A_u),\operatorname{IoU}(b_u,b_v),|b_u\cap b_v|/A_v]
    \end{aligned}
\end{equation}
\rev{where $b_i=(c^x_i,c^y_i,w_i,h_i,A_i)$ is the center, width, height, and area representation of box $i$, $\Delta x=c^x_v-c^x_u$, $\Delta y=c^y_v-c^y_u$, and $\rho=\sqrt{\Delta x^2+\Delta y^2}$. For both the source actor $a$ and every other detected person $j$, we pool feature tokens $p_a$ and $p_j$, respectively, from the dense DINO feature map and build}
\begin{equation}
    z_j
    =
    \operatorname{MLP}_{\mathrm{in}}
    \left(
        \left[
            q,\,
            p_a,\,
            p_j,\,
            \rev{r(a,j)}
        \right]
    \right)
    \quad j\neq a
\end{equation}

Each token $z_j$ is a node in the graph. A node is therefore not an actor by itself, but a pairwise membership hypothesis conditioned on source actor $a$: \textit{if query $q$ proposes a group activity for actor $a$, should candidate $j$ belong to that group?} 
This representation could be scored directly by the MLP membership head, but doing so would evaluate each pair $(a,j)$ independently.

\begin{figure}[t]
    \centering
    \includegraphics[width=\linewidth]{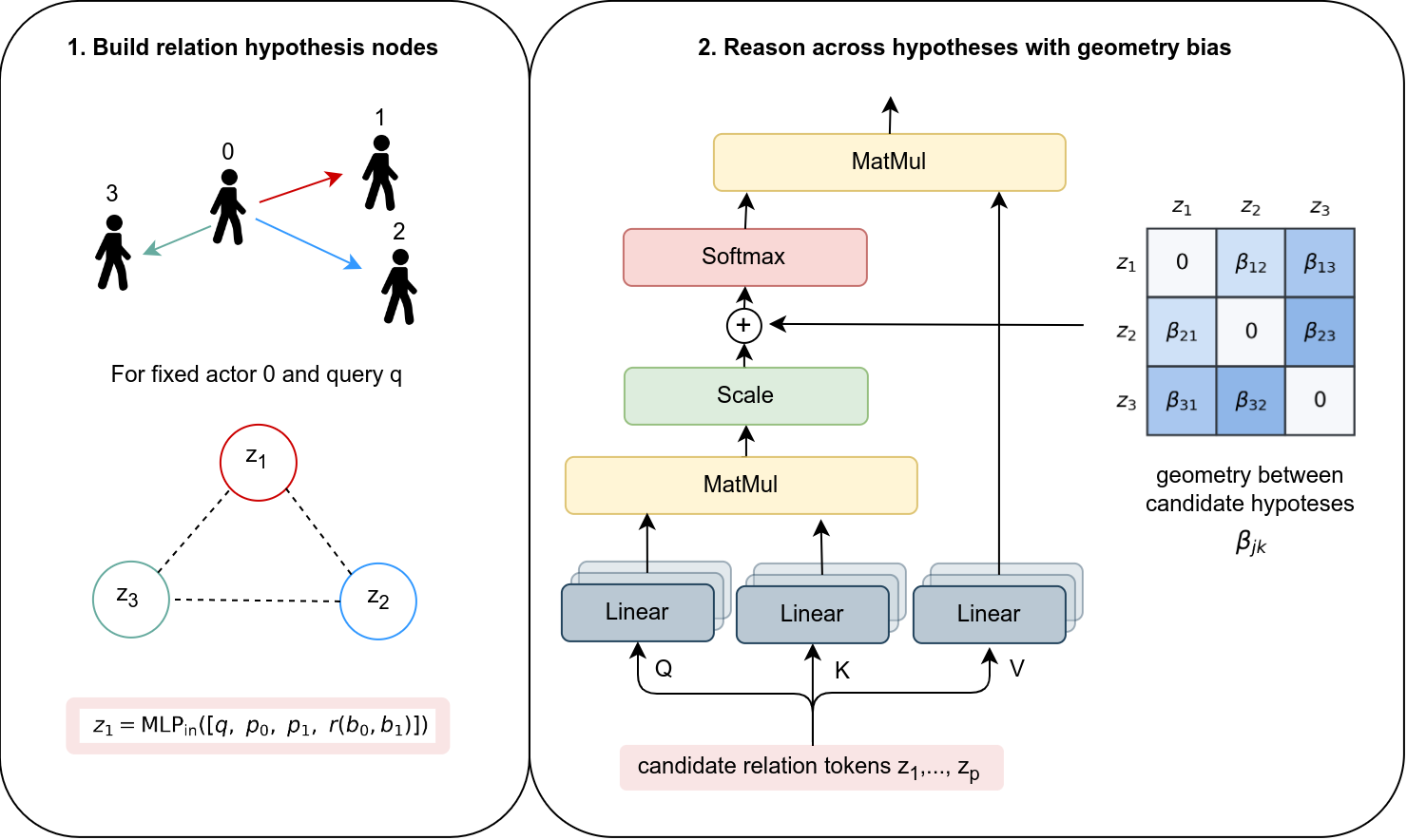}
    \caption{Geometry-biased graph reasoning for one fixed source actor $a$ and group query $q$. AGORA first builds candidate-relation nodes $z_j$, then injects candidate-candidate geometry $r(j,k)$ as an attention bias $\beta_{jk}$ before softmax.}
    \label{fig:graph-transformer}
\end{figure}

Instead, for the fixed pair $(a,q)$, AGORA builds a complete graph over the candidate tokens $\{z_j\}_{j\neq a}$ representing pairwise relationship hypotheses, as illustrated in \cref{fig:graph-transformer}.
The graph edges connect two candidate hypotheses, $z_j$ and $z_k$, and carry candidate-candidate geometry \rev{$r(j,k)$ from \cref{eq:pair-geometry}} as an attention bias. 
\rev{Thus, the same geometry function enters the module in two roles: $r(a,j)$ anchors each node to the source actor, while $r(j,k)$ lets different candidate hypotheses exchange information according to the spatial arrangement of the candidates.}

As shown in \cref{fig:graph-transformer}, at each graph-transformer layer the pairwise geometry from \cref{eq:pair-geometry} is projected into an attention bias
\begin{equation}
    \beta_{jk}=\operatorname{MLP}_{\mathrm{geo}}\!\left(r(j,k)\right)
\end{equation}
and added inside the self-attention logits:
\begin{equation}
    \tilde{z}_j
    =
    \sum_{k\neq a}
    \operatorname{softmax}_{k}
    \left(
        \frac{Q_j^\top K_k}{\sqrt{d}}
        +
        \beta_{jk}
    \right)
    V_k
\end{equation}
where $Q_j$, $K_k$, and $V_k$ are the query, key, and value projections of the candidate-relation tokens, and $d$ is the attention dimension. 
Compared to vanilla self-attention, the geometry bias $\beta_{jk}$ adds candidate-candidate spatial layout directly to the attention logits.
The attention update is used inside each transformer block with residual connections, feed-forward layers, and layer normalization.

Finally, the membership head consists of an MLP scoring each contextualized candidate:
\begin{equation}
    m_j
    =
    \operatorname{MLP}_{\mathrm{mem}}
    \left([z_j,\tilde{z}_j]\right)
\end{equation}
The output is a membership probability $\sigma(m_j)$ for every candidate person. The source actor is masked during membership prediction and is added back to the predicted group by construction.

This contextualization gives the final membership MLP a broader view than independent pairwise scoring. 
Consider for instance a query whose group-action head predicts interaction \emph{Queueing}. The node $z_j$ may encode that candidate $j$ is behind actor $a$, while another node $z_k$ encodes that candidate $k$ is in front of $a$. Through graph attention, $z_j$ can attend to $z_k$ and use the bias \rev{$r(j,k)$} to observe the larger ordering $k \rightarrow a \rightarrow j$. The membership score for $j$ is therefore not based only on the pair $(a,j)$, but on how that pair fits into the configuration of the other candidate hypotheses for the same actor and query.

\subsection{Actor-Hypothesis Consensus}
\label{sec:actor-hypothesis-consensus}

Actor-conditioned decoding produces one group hypothesis per source actor and group query. 
This creates useful redundancy: if a group contains several people, different actors can independently propose the same group from their own visual evidence.
The consensus module turns this redundancy into a structured voting problem over actor-conditioned hypotheses. It first thresholds the membership probabilities of each actor-query hypothesis and adds the source actor, producing a discrete member set. It then groups hypotheses that predict the same member set and treats them as multiple witnesses for the same group. Finally, it merges their class distributions with a reliability-weighted vote and increases the score of groups supported by several actors.

This design follows the motivation of AGORA: visual evidence is not equally visible from every participant.  
If one actor provides a clearer view of the interaction, its hypothesis should contribute more through the activation score. 
At the same time, repeated proposals of the same member set corroborate the group, while low-confidence person detections, which often correspond to small or ambiguous people, contribute less to the final score.

\rev{Formally, let $h=(a,q)$ denote the hypothesis produced by group query $q\in Q_{\mathrm{gr}}$ for source actor $a$. As defined in \cref{sec:person-conditioned-decoding}, the group-action probabilities are $\pi_h=\pi_q$, and the hypothesis activation head outputs $x_h=\sigma(a_q)$. The detector provides source-person confidence $s_a$, while the membership head of \cref{sec:graph-transformer-group-reasoning} gives $\mu_{h,j}=\sigma(m_{h,j})$ for each detected person $j$. The discrete member set is}
\begin{equation}
    \label{eq:consensus-membership}
    M_h
    =
    \{a\}
    \cup
    \{j \neq a \mid \mu_{h,j} \geq \tau_m\}
\end{equation}
where $\tau_m$ is the membership threshold. All hypotheses that predict the same member set form a witness set $\mathcal{H}_M = \{h \mid M_h = M\}$.
Each witness receives a reliability weight $w_h$ given by the product of source-person confidence $s_a$, activation probability $x_h$, and average membership confidence over the predicted partners. 
The final class score for member set $M$ is
\begin{equation}
    \label{eq:consensus-score}
    S_M(c)
    =
    \sum_{h \in \mathcal{H}_M}
    w_h \rev{\pi_h(c)}
\end{equation}
so compatible witnesses add support instead of being collapsed to a single view.
The final output contains one group detection per member set $M$, with box equal to the union of its member boxes and class scores $S_M$.
Thus, actor-level evidence is preserved during decoding and graph reasoning, while duplicate group predictions are removed by consensus.
In \cref{sec:ablation-study}, we compare this support-based consensus with simpler alternatives and show the effectiveness of the proposed design.

\section{Experimental Setting}
\label{sec:experimental-setting}

\subsection{Datasets}
\label{sec:datasets}

We evaluate AGORA on two group activity detection benchmarks: NVI-DET and Caf\'e.

\textbf{NVI-DET.}
NVI-DET~\cite{NVIDEHR} evaluates non-verbal interaction detection in crowded social images. The annotations cover 22 fine-grained labels organized into five attributes: expression, gesture, posture, gaze, and touch. Expression, gesture, and posture define 16 individual classes, while gaze and touch define 6 group classes.
We follow the official evaluation protocol and report mean recall at the top 25, 50, and 100 predictions, together with average recall (AR).

\textbf{Caf\'e.}
Caf\'e~\cite{PracticalGAD} is a group activity detection benchmark built from crowded caf\'e scenes with multiple social groups and outliers. It defines six group activity classes: queueing, ordering, eating/drinking, working/studying, fighting, and taking selfie. Unlike NVI-DET, Caf\'e is focused on group-level activities only.
\rev{We follow the official split protocols, including split by view, which evaluates scenes from held-out camera viewpoints, and split by place, which evaluates held-out caf\'e environments and is therefore the harder setting.}
Following Kim et al.~\cite{PABU}, we operate on a frame level without adding any additional temporal context. We report Gr-mAP@1.0, Gr-mAP@0.5, and Outlier mIoU under the standard evaluation protocol of Caf\'e~\cite{PracticalGAD}. Gr-mAP@1.0 requires the predicted group to identify all actors in the ground-truth group exactly, while Gr-mAP@0.5 accepts partial group recovery when the predicted and ground-truth member sets reach an IoU of 0.5. Outlier mIoU measures how well methods separate people who do not belong to any annotated group.

\subsection{Implementation Details}
\label{sec:implementation-details}

AGORA uses a frozen DINOv2 visual backbone~\cite{DINOv2} to extract dense image features and receives a fixed set of person boxes as input. 
On NVI-DET, these boxes come from a frozen RF-DETR detector~\cite{RFDETR} with the same DINOv2 backbone,  which we pre-train on the NVI-DET training-set person annotations; on Caf\'e, the standard protocol uses ground-truth person boxes.
We use the actor-hypothesis consensus described in \cref{sec:actor-hypothesis-consensus} for both benchmarks. 
On NVI-DET, consensus uses membership threshold $\tau_m=0.50$, followed by relation-level non-maximum suppression with IoU threshold 0.7. 
On Caf\'e, where the official output is a single disjoint group assignment per clip, we greedily keep non-overlapping consensus groups with $\tau_m=0.45$.
We train AGORA with Hungarian matching between predicted queries and actor-conditioned targets. The objective combines classification, hypothesis-activation, and group-membership losses. For both DINOv2 AGORA models, we set $\lambda_{\mathrm{cls}}=1.0$; for $\lambda_{\mathrm{act}}$, we use 0.2 for individual queries and 1.0 for group queries, and set the group-membership weight to 1.0.
Models are optimized with Adam, using a cosine learning-rate schedule. We train for 80 epochs on NVI-DET and 50 epochs on Caf\'e.

\section{Results}
\label{sec:results}

\begin{table*}[t]
\centering
\caption{Comparison on NVI-DET. Mean recall is reported at top-25, top-50, and top-100 predictions, together with average recall (AR).}
\label{tab:nvi-results}
\small
\setlength{\tabcolsep}{3.2pt}
\begin{tabular}{lcccccccc}
\toprule
Method & \multicolumn{4}{c}{Validation} & \multicolumn{4}{c}{Test} \\
\cmidrule(lr){2-5}\cmidrule(lr){6-9}
& mR@25 & mR@50 & mR@100 & AR & mR@25 & mR@50 & mR@100 & AR \\
\midrule
m-QPIC~\cite{QPIC} & 56.89 & 69.52 & 78.36 & 68.26 & 59.44 & 71.46 & 80.07 & 70.32 \\
m-CDN~\cite{CDN} & 55.57 & 71.06 & 78.81 & 68.48 & 59.01 & 72.94 & 82.61 & 71.52 \\
m-GEN-VLKT~\cite{GENVLKT} & 50.59 & 70.87 & 80.08 & 67.18 & 56.68 & 74.32 & 84.18 & 71.72 \\
NVI-DEHR~\cite{NVIDEHR} & 54.85 & 73.42 & 85.33 & 71.20 & 59.46 & 76.01 & 88.52 & 74.67 \\
GroupHOI~\cite{GroupHOI} & 55.67 & \underline{76.73} & 87.16 & 73.19 & 62.67 & 76.57 & 86.42 & 75.21 \\
Kim et al.~\cite{PABU} & \underline{59.43} & 76.62 & \underline{87.43} & \underline{74.49} & \underline{63.59} & \underline{80.62} & \underline{91.34} & \underline{78.52} \\
\midrule
AGORA (ours) & \textbf{70.01} & \textbf{85.18} & \textbf{94.15} & \textbf{83.11} & \textbf{68.75} & \textbf{88.31} & \textbf{95.36} & \textbf{84.14} \\
\bottomrule
\end{tabular}
\end{table*}

\begin{table*}[t]
\centering
\caption{Comparison on Caf\'e under the standard split-by-view and split-by-place evaluation settings.}
\label{tab:cafe-results}
\small
\setlength{\tabcolsep}{4.2pt}
\begin{tabular}{lcccccc}
\toprule
Method & \multicolumn{3}{c}{Split by view} & \multicolumn{3}{c}{Split by place} \\
\cmidrule(lr){2-4}\cmidrule(lr){5-7}
& Gr-mAP@1.0 & Gr-mAP@0.5 & Outlier mIoU & Gr-mAP@1.0 & Gr-mAP@0.5 & Outlier mIoU \\
\midrule
Joint~\cite{JointSocialGroups} & 14.05 & 36.08 & 60.63 & 8.39 & 27.76 & 56.94 \\
JRDB-base~\cite{JRDBAct} & 15.43 & 37.40 & 63.91 & 9.42 & 26.23 & 51.53 \\
HGC~\cite{HGC} & 6.55 & 26.29 & 57.23 & 3.50 & 19.97 & 57.42 \\
Practical GAD / Caf\'e-base~\cite{PracticalGAD} & \underline{18.84} & 40.22 & 67.64 & 10.85 & 30.90 & 63.93 \\
ProGraD~\cite{ProGraD} & 16.85 & 43.42 & \underline{70.42} & \underline{17.03} & \underline{39.11} & \underline{67.89} \\
Kim et al.~\cite{PABU} & 18.23 & \textbf{46.88} & 67.62 & 10.65 & 39.03 & 63.60 \\
\midrule
AGORA (ours) & \textbf{34.21} & \underline{46.11} & \textbf{74.76} & \textbf{31.77} & \textbf{43.11} & \textbf{72.21} \\
\bottomrule
\end{tabular}
\end{table*}

\subsection{Comparison with State-of-the-Art Methods}
\label{sec:sota-comparison}

\rev{Tables~\ref{tab:nvi-results} and~\ref{tab:cafe-results} summarize the main reported results on NVI-DET and Caf\'e. For Caf\'e, we follow the standard evaluation protocol and report split-by-view and split-by-place results using the original publication metrics.}

On NVI-DET, AGORA improves over prior methods across all reported metrics on both validation and test splits. 
We highlight mR@25 as the most selective metric, as it evaluates recall among only the highest-ranked predictions. 
On the most selective mR@25 metric, AGORA improves the previous best method of Kim et al.~\cite{PABU} by over 5.1 points on the test set and 10.58 points on the val set.
This shows that the actor-conditioned formulation improves not only coverage at larger prediction budgets, but also the quality of the top-ranked relational hypotheses. 
Overall, AGORA improves val and test AR from 74.49 to 83.11 and from 78.52 to 84.14 respectively.

On Caf\'e, AGORA is evaluated under the standard split-by-view and split-by-place settings. 
On split by view, AGORA improves Gr-mAP@1.0 by 15.37 points and reaches the best Outlier mIoU.
\rev{It slightly trails Kim et al.~\cite{PABU} on split-by-view Gr-mAP@0.5 (46.11 vs. 46.88), suggesting a small trade-off in relaxed group-matching performance for substantially better exact group recovery.}

The split-by-place setting is the most challenging one, as it evaluates generalization to unseen caf\'e environments. 
In this setting, AGORA improves all metrics, particularly Gr-mAP@1.0 from 17.03 to 31.77, a gain of 14.74 points over the strongest prior result. 
The gain at Gr-mAP@1.0 is particularly important because this metric requires exact group membership and therefore directly measures whether the model forms the correct social groups.

\subsection{Ablation Study}
\label{sec:ablation-study}

\noindent\textbf{Contribution ladder.}
\begin{center}
\centering
\captionof{table}{Ablation ladder on the NVI-DET test set. We progressively add actor conditioning, graph-transformer membership reasoning, and actor-hypothesis consensus to the global-query baseline.}
\label{tab:nvi-ablation-ladder}
\small
\setlength{\tabcolsep}{3.2pt}
\begin{tabular}{lcccc}
\toprule
Model & mR@25 & mR@50 & mR@100 & AR \\
\midrule
Baseline & 62.30 & 76.05 & 94.04 & 77.46 \\
+ Actor cond. & 65.62 & 81.98 & 92.10 & 79.90 \\
+ Graph trans. & 67.59 & 83.39 & 92.07 & 81.01 \\
+ Consensus & \textbf{68.75} & \textbf{88.31} & \textbf{95.36} & \textbf{84.14} \\
\bottomrule
\end{tabular}
\end{center}

\cref{tab:nvi-ablation-ladder} isolates each component on the NVI-DET test set. The baseline is a non-actor-centric global-query model: it uses the same DINOv2 features and detected people as input, but predicts scene-level group queries directly with one membership vector over all detected people for each group query. This tests whether strong image features and person boxes are sufficient without source-actor conditioning.

The second row replaces these global group queries with actor-conditioned queries. For each detected person, the model decodes hypotheses from that actor's viewpoint and predicts the activity and members of the actor-conditioned group. Membership is still predicted with the pairwise MLP head: each candidate is scored from its relation to the source actor and query, without allowing candidate hypotheses to exchange information. This change raises AR from 77.46 to 79.90, showing the benefit of source-actor conditioning.

The third row adds the graph-transformer membership module. Instead of scoring each candidate member independently from the actor-query pair, candidate-relation tokens exchange information through geometry-biased attention before the final membership prediction. Rows without consensus keep actor-conditioned hypotheses as independent detections and rely on the same final NMS, without merging compatible witnesses. Finally, actor-hypothesis consensus gives the strongest complete model at 84.14 AR. Overall, AGORA improves AR by 6.68 points over the baseline, with particularly large gains at mR@50.

\noindent\textbf{Backbone and foundation features.}
\begin{table}[t]
\centering
\caption{Backbone ablation on the NVI-DET test set. $\Delta$AR is computed with respect to the global-query baseline using the same backbone.}
\label{tab:nvi-backbone-ablation}
\small
\setlength{\tabcolsep}{2.0pt}
\begin{tabular}{llccccc}
\toprule
Backbone & Model & mR@25 & mR@50 & mR@100 & AR & $\Delta$AR \\
\midrule
ResNet & Baseline & 47.38 & 71.28 & 87.86 & 68.84 & -- \\
ResNet & AGORA & 58.53 & 80.49 & 93.63 & 77.55 & \textbf{+8.71} \\
\midrule
DINOv2 & Baseline & 62.30 & 76.05 & 94.04 & 77.46 & -- \\
DINOv2 & AGORA & \textbf{68.75} & \textbf{88.31} & \textbf{95.36} & \textbf{84.14} & \textbf{+6.68} \\
\bottomrule
\end{tabular}
\end{table}

\rev{Prior approaches rely on heterogeneous visual representations, ranging from conventional CNN features with auxiliary pose cues~\cite{PABU}, to VLM features~\cite{GroupHOI}, and DINO-based features~\cite{ProGraD}. We therefore disentangle the effect of the visual backbone from that of the proposed method.}
\rev{The DINOv2 global-query baseline corresponds to the first row of \cref{tab:nvi-ablation-ladder} and is much stronger than its ResNet counterpart, raising test AR from 68.84 to 77.46.} However, DINOv2 alone is not sufficient: this baseline still does not surpass the strongest prior methods in \cref{tab:nvi-results}. The state-of-the-art result is obtained only after adding AGORA's actor-conditioned decoding, graph membership reasoning, and consensus, which raises the DINOv2 model to 84.14 AR.

The ResNet comparison provides the complementary control. AGORA with ResNet reaches 77.55 AR, comparable to previous state-of-the-art systems, and improves its own ResNet baseline by 8.71 points. This is expected because AGORA is designed around rich foundation-model region features, including the cropped actor and candidate features consumed by the membership transformer, which are more informative with DINOv2 than with a conventional ResNet. In this sense, using DINOv2 is part of the proposed approach, serving as a learned visual representation alternative to external structured cues such as the pose detector used by Kim et al.~\cite{PABU}. We hence demonstrate that state-of-the-art results are not reached simply by replacing the backbone, but by the proposed AGORA method, which improves both backbone baselines. The corresponding Caf\'e backbone ablation is in \externalcref{app:cafe-ablations}.

\noindent\textbf{Graph reasoning utility.}
\begin{table}[t]
\centering
\caption{Graph reasoning ablation on NVI-DET test.}
\label{tab:nvi-graph-utility-ablation}
\small
\setlength{\tabcolsep}{3.2pt}
\begin{tabular}{lcccc}
\toprule
Variant & mR@25 & mR@50 & mR@100 & AR \\
\midrule
Pairwise MLP + geom. & 68.04 & 84.69 & 94.48 & 82.40 \\
Self-attention, no bias & 65.90 & 86.27 & 94.19 & 82.12 \\
AGORA & \textbf{68.75} & \textbf{88.31} & \textbf{95.36} & \textbf{84.14} \\
\bottomrule
\end{tabular}
\end{table}

\cref{tab:nvi-graph-utility-ablation} compares three implementations of the membership reasoning module while keeping the same actor-conditioned decoder and final consensus. In all variants, for a fixed source actor $a$ and group query $q$, each candidate person $j$ is represented by the same pairwise token built from the query, the source-actor feature, the candidate feature, and the source-candidate geometry $r(a,j)$.

The first variant removes candidate-candidate communication: the membership MLP scores each candidate $j$ independently from this pairwise token. This is a strong baseline, reaching 82.40 AR, and shows that actor-conditioned visual features plus relative actor-candidate geometry already provide useful membership cues. The self-attention variant projects the same candidate tokens and applies a standard transformer encoder over all candidates for the fixed actor-query pair. It therefore allows candidates to exchange information, but the attention weights are learned only from token similarity; no candidate-candidate box geometry $r(j,k)$ is injected as an attention bias.

The full AGORA graph transformer keeps the same tokens, but adds the learned geometry bias $\beta_{jk}$ from \cref{sec:graph-transformer-group-reasoning} to the attention logits. This version performs best, reaching 84.14 AR. The comparison indicates that the gain does not come only from exposing the MLP to pairwise geometry, nor only from adding generic self-attention: the most effective variant is the one where candidate hypotheses communicate through attention that is explicitly conditioned on their spatial layout.

\noindent\textbf{Consensus analysis.}
\begin{table}[t]
\centering
\caption{Consensus ablation on the NVI-DET test set.}
\label{tab:nvi-consensus-ablation}
\small
\setlength{\tabcolsep}{2.4pt}
\begin{tabular}{lcccc}
\toprule
Merge rule & mR@25 & mR@50 & mR@100 & AR \\
\midrule
Best witness & 62.19 & 86.15 & 95.05 & 81.13 \\
Uniform & 66.77 & 87.92 & \textbf{95.37} & 83.35 \\
AGORA consensus & \textbf{68.75} & \textbf{88.31} & 95.36 & \textbf{84.14} \\
\bottomrule
\end{tabular}
\end{table}

\cref{tab:nvi-consensus-ablation} \rev{analyzes actor-hypothesis consensus on the NVI-DET test set}. We compare three ways of merging compatible actor-conditioned witnesses after the graph membership module. Best witness keeps only the highest-scoring hypothesis for each predicted member set, while uniform averaging treats all witnesses equally. AGORA consensus combines reliability weighting with support from multiple actor-conditioned witnesses, as explained in \cref{sec:actor-hypothesis-consensus}.
The results show that support from multiple witnesses improves the ranked NVI detections. Uniform averaging is stronger than choosing a single witness, indicating that compatible actor viewpoints provide complementary evidence. The full AGORA consensus performs best overall, improving AR to 84.14 and giving the strongest top-ranked recall at mR@25 and mR@50. This confirms that the final state-of-the-art result in \cref{tab:nvi-results} is not only due to producing actor-conditioned hypotheses, but also to merging them with a structured consensus rule. We report the corresponding Caf\'e ablation in \externalcref{app:cafe-ablations}.

\begin{figure*}[t]
    \centering
    \includegraphics[width=0.96\textwidth]{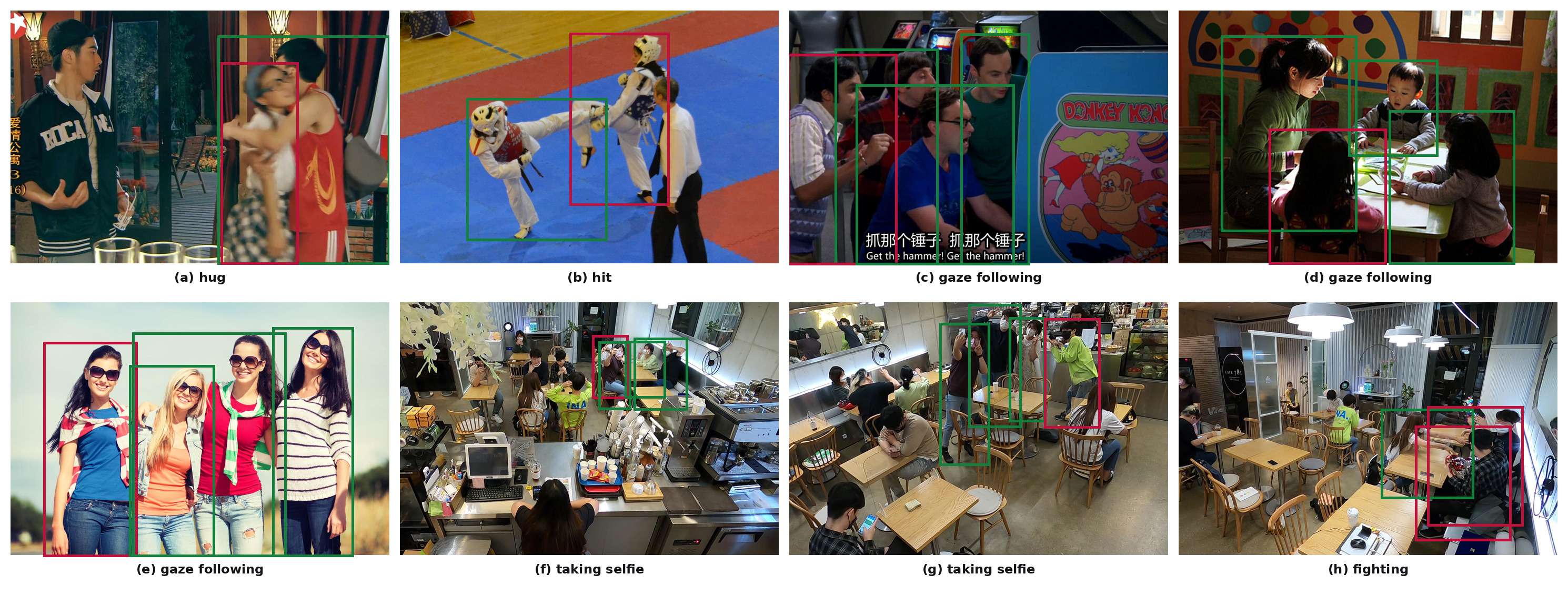}
    \caption{Qualitative actor-conditioned recovery. Green actors recover the ground-truth action and group, while red actors do not.}
    \label{fig:actor-asymmetry-qualitative}
\end{figure*}

\subsection{Qualitative Results}
\label{sec:qualitative-results}

\noindent\textbf{Actor-conditioned recovery.}
The examples in \cref{fig:actor-asymmetry-qualitative} illustrate the hypothesis behind AGORA: different actors in the same interaction can carry asymmetric visual evidence, so action and membership predictions missed from one viewpoint may be recovered from another actor-conditioned hypothesis. This effect appears in 24.8\% of recoverable multi-actor groups on NVI-DET and 19.7\% on Caf\'e; we provide the full quantitative analysis in \externalcref{app:actor-recovery-diagnosis}.

\noindent\textbf{Qualitative examples.}
\cref{fig:actor-asymmetry-qualitative} shows that asymmetric evidence often comes from pose: one actor may express the hug more clearly in (a), raise a foot or hands in fighting/hitting actions in (b,h), or lift a phone in taking-selfie scenes in (f,g). Conversely, occlusion can make an otherwise relevant actor less reliable, as in (d). In larger groups, actors that are spatially detached from the others, such as people behind or on the side in (c,e), may miss the relation, while the remaining actors still recover the group and allow consensus to preserve the correct interaction. Failure cases are discussed in \externalcref{app:cafe-per-class-analysis,app:nvi-classwise-recall}.

\section{Conclusion and Perspectives}
\label{sec:conclusion-and-perspectives}

We introduced AGORA, an actor-centric framework for group activity detection that preserves individual viewpoints throughout relational reasoning. AGORA lets each detected actor propose group hypotheses, refines memberships with a geometry-biased graph transformer, and merges corroborated hypotheses through consensus. This targets a central property of crowded social scenes: evidence is often asymmetric, with some actors providing clearer cues than others.
Experiments on NVI-DET and Caf\'e show consistent gains over strong baselines and prior methods, while ablations confirm that actor conditioning, graph-based membership reasoning, and consensus each contribute to the final performance. \rev{Qualitative results and quantitative analysis further show that preserving multiple actor views can recover relational evidence that would otherwise be lost.}
\rev{Current limitations include the propagation of missed, mislocalized, or spurious person detections to group formation and top-$K$ hypothesis ranking, as analyzed in \externalcref{app:nvi-person-box-sensitivity}. Moreover, image-level reasoning cannot exploit inherently spatio-temporal Caf\'e activities such as \textit{fighting} or \textit{queueing}, where motion and ordering cues across frames may be decisive. Future work could extend AGORA with temporal evidence, stronger uncertainty modeling in consensus, and richer multimodal or contextual cues while keeping actor-conditioned relational reasoning at its core.}

\section{Acknowledgments}
This project was made possible by the use of the FactoryIA supercomputer, financially supported by the Ile-De-France Regional Council.

\clearpage
{
    \small
    \bibliographystyle{ieeenat_fullname}
    \bibliography{main}
}

\ifdefined\includeSupplementInMain
    % Supplementary material included by main.tex, after the main bibliography.
\maketitlesupplementary
\appendix
\crefalias{section}{appendix}
\ifdefined\nolinenumbers\nolinenumbers\fi

\section{Model Configuration Details}
\label{app:model-configuration}

For completeness, \cref{tab:best-model-configuration} reports the architectural counts used by the AGORA models in \externalcref{tab:nvi-results,tab:cafe-results}. Both use a frozen DINOv2-B/14 backbone, a three-layer actor-conditioned encoder, a three-layer actor-conditioned decoder, and one graph-transformer layer for membership refinement. NVI-DET uses separate individual and group query sets, while Caf\'e uses group queries only because its protocol evaluates group activities and outlier assignments.

\begin{table}[h]
\centering
\caption{Architectural configuration of the best AGORA models reported in \externalcref{tab:nvi-results,tab:cafe-results}.}
\label{tab:best-model-configuration}
\small
\setlength{\tabcolsep}{5pt}
\begin{tabular}{lcc}
\toprule
Configuration & NVI-DET & Caf\'e \\
\midrule
Actor-conditioned encoder layers & 3 & 3 \\
Actor-conditioned decoder layers & 3 & 3 \\
Graph-transformer layers & 1 & 1 \\
Individual queries & 5 & 0 \\
Group queries & 5 & 6 \\
\bottomrule
\end{tabular}%
\end{table}

\begin{table}[h]
\centering
\caption{Trainable parameter comparison on Caf\'e. Counts for prior work are reported by ProGraD~\cite{ProGraD}; for AGORA, we report the trainable parameter count of the model checkpoint used for the reported Café results and exclude the frozen DINOv2-B/14 backbone.}
\label{tab:cafe-parameter-comparison}
\small
\setlength{\tabcolsep}{4pt}
\begin{tabular}{lccc}
\toprule
Method & Backbone & Full FT & Trainable params \\
\midrule
Practical GAD~\cite{PracticalGAD} & ResNet-18 & Yes & 22.77 M\\
ProGraD~\cite{ProGraD} & DINOv2 & No & 10.68 M\\
ProGraD~\cite{ProGraD} & DINOv2 & Yes & 97.28 M\\
\textbf{AGORA} & DINOv2 & No & \textbf{10.29 M} \\
\bottomrule
\end{tabular}%
\end{table}

\cref{tab:cafe-parameter-comparison} compares trainable parameters with the counts reported by ProGraD~\cite{ProGraD}, and complements the Caf\'e performance comparison in \externalcref{tab:cafe-results}. AGORA trains a 10.29M-parameter actor-conditioned reasoning head on top of frozen DINOv2-B/14 features, comparable to the parameter-efficient ProGraD setting.

\section{Additional Caf\'e Ablations}
\label{app:cafe-ablations}
\label{app:cafe-backbone-ablation}

\paragraph{Backbone on Caf\'e.}
\cref{tab:cafe-backbone-ablation} complements the NVI-DET backbone ablation in \externalcref{tab:nvi-backbone-ablation}. AGORA improves both Caf\'e backbone baselines: the DINOv2 variant gives the best results, while the ResNet variant still improves strongly over its baseline and surpasses Kim et al.~\cite{PABU} on strict Gr-mAP@1.0 and Outlier mIoU.

\begin{table}[t]
\centering
\caption{Backbone ablation on the Caf\'e split-by-place test set, complementing the NVI-DET backbone ablation in \externalcref{tab:nvi-backbone-ablation}.}
\label{tab:cafe-backbone-ablation}
\small
\setlength{\tabcolsep}{2.0pt}
\begin{tabular}{llccc}
\toprule
Backbone & Model & Gr-mAP@1.0 & Gr-mAP@0.5 & Outlier mIoU \\
\midrule
ResNet & Baseline & 5.74 & 22.33 & 61.90 \\
ResNet & AGORA & 12.69 & 23.45 & 63.71 \\
\midrule
DINOv2 & Baseline & 18.05 & 29.62 & 65.03 \\
DINOv2 & AGORA & \textbf{31.77} & \textbf{43.11} & \textbf{72.21} \\
\bottomrule
\end{tabular}
\end{table}

\newpage
\paragraph{Consensus on Caf\'e.}
\label{app:cafe-consensus-ablation}

\cref{tab:cafe-consensus-ablation} complements the NVI-DET consensus ablation in \externalcref{tab:nvi-consensus-ablation} on Caf\'e, where each clip must be converted into a single disjoint group assignment and conflicting hypotheses compete directly. The best-witness rule gives strong relaxed Gr-mAP@0.5 but lower exact group recovery and outlier separation, while uniform averaging is worse. AGORA consensus first merges actor-conditioned witnesses with the reliability weight in Eq.~\externalref{eq:consensus-score}. For Caf\'e only, the postprocessor then ranks disjoint candidate groups using the resulting consensus score, a mean pairwise member affinity estimated from directed actor-member membership probabilities, and the number of supporting witnesses. This improves strict Gr-mAP@1.0 and outlier mIoU while retaining most of the relaxed Gr-mAP@0.5.

\begin{center}
\captionof{table}{Consensus ablation on the Caf\'e split-by-place test set, complementing the NVI-DET consensus ablation in \externalcref{tab:nvi-consensus-ablation}. The Caf\'e postprocessor ranks disjoint candidate groups using the consensus score, mean member affinity, and witness support.}
\label{tab:cafe-consensus-ablation}
\small
\setlength{\tabcolsep}{2.0pt}
\begin{tabular}{lccc}
\toprule
Merge rule & Gr-mAP@1.0 & Gr-mAP@0.5 & Outlier mIoU \\
\midrule
Best witness & 29.64 & \textbf{43.87} & 68.30 \\
Uniform & 28.16 & 41.94 & 67.59 \\
AGORA consensus & \textbf{31.77} & 43.11 & \textbf{72.21} \\
\bottomrule
\end{tabular}
\end{center}

\paragraph{Consensus weight factors.}
The reliability weight in Eq.~\externalref{eq:consensus-score} is
\begin{equation}
    w_h
    =
    s_a \, x_h \,
    \frac{1}{|M_h|-1}
    \sum_{j \in M_h \setminus \{a\}} \mu_{h,j},
\end{equation}
where $s_a$ is the source-actor confidence, $x_h$ is the group-interaction activation probability, and $\mu_{h,j}$ is the membership probability assigned to person $j$. These factors discount uncertain detections, suppress inactive actor-query hypotheses, and favor groups whose partners are consistently supported from the source actor's viewpoint. Summing $w_h\pi_h(c)$ over witnesses then gives higher support to member sets independently recovered from multiple actors.

\section{Robustness Diagnostics}
\label{app:nvi-person-box-sensitivity}
\suppressfloats[t]

\begin{table}[!ht]
\caption{NVI-DET sensitivity to person boxes on the test set.}
\label{tab:nvi-person-box-sensitivity}
\centering
\small
\setlength{\tabcolsep}{4pt}
\begin{tabular}{lcccc}
\toprule
Person boxes & mR@25 & mR@50 & mR@100 & AR \\
\midrule
RF-DETR detections & 68.75 & 88.31 & 95.36 & 84.14 \\
GT boxes & \textbf{69.91} & \textbf{90.69} & \textbf{98.62} & \textbf{86.40} \\
\bottomrule
\end{tabular}
\end{table}

\cref{tab:nvi-person-box-sensitivity} assesses the sensitivity of AGORA to the person boxes used as input.
We use NVI-DET rather than Caf\'e because Caf\'e evaluation is defined over fixed actor-track indices; replacing those tracks with detections would add a separate detection-to-track association problem. The RF-DETR row is the detected-box setting from the main paper, while the GT-box row isolates relational activity recognition from localization errors. GT boxes improve AR by 2.26 points, showing moderate sensitivity to upstream person localization while indicating that detector errors alone do not account for the remaining performance gap.

\paragraph{Membership threshold.}
\label{app:nvi-tau-sensitivity}

\begin{table}[!ht]
\centering
\caption{Sensitivity analysis of parameter $\tau_m$ on NVI test set.}
\label{tab:nvi-tau-sensitivity}
\small
\setlength{\tabcolsep}{2.5pt}
\begin{tabular}{lccc}
\toprule
$\tau_m$ & AR individual & AR group & AR \\
\midrule
0.40 & \textbf{84.95} & \textbf{82.11} & \textbf{84.17} \\
0.45 & 84.94 & 82.10 & 84.16 \\
0.50 & 84.94 & 82.02 & 84.14 \\
0.55 & 84.92 & 81.91 & 84.10 \\
0.60 & 84.91 & 81.88 & 84.08 \\
\bottomrule
\end{tabular}
\end{table}

\cref{tab:nvi-tau-sensitivity} varies the $\tau_m$ parameter in Eq.~\externalref{eq:consensus-membership}, which controls the membership-probability threshold used to decide whether candidate person $j$ belongs to a hypothesis. 
Results are stable from 0.4 to 0.6, with only minor AR variations. We use $\tau_m=0.5$ for all other experiments, selected on the validation set.

\paragraph{Actor-conditioned recovery.}
\label{app:actor-recovery-diagnosis}

\cref{tab:actor-recovery-diagnosis} assesses the fundamental assumption behind AGORA: actors in the same interaction often carry asymmetric visual evidence, making a single global representation suboptimal. We therefore ask whether correct groups are sometimes visible from only a subset of actor-conditioned hypotheses. For each multi-actor ground-truth group, we measure whether the correct member set and class are recovered by at least one source actor, or by every actor in the group. The gap between these quantities estimates the interactions that can be recovered only if each actor is allowed to propose its own hypothesis before consensus reasons across the different viewpoints.

This effect is substantial on both datasets. On NVI-DET, 19.07\% of multi-actor groups are recovered only from a subset of actor viewpoints, corresponding to 24.8\% of recoverable groups. Caf\'e shows the same trend, with 16.94\% recovered only from a subset of viewpoints. These results support the central premise of AGORA: social evidence is often asymmetric, and letting each actor propose hypotheses before consensus preserves useful predictions that would otherwise be lost.
Qualitative examples of such recovery cases are shown in the main paper in \externalcref{sec:qualitative-results}.

\begin{center}
\captionof{table}{Actor-recovery diagnosis on multi-actor ground-truth groups. \emph{Recovered} is the gap between \emph{Any actor} and \emph{All actors}.}
\label{tab:actor-recovery-diagnosis}
\small
\setlength{\tabcolsep}{3.4pt}
\begin{tabular}{lcccc}
\toprule
Dataset & Any actor & All actors & Recovered & Rec./Any \\
\midrule
NVI-DET & 76.93\% & 57.86\% & 19.07\% & 24.8\% \\
Caf\'e & 85.94\% & 69.01\% & 16.94\% & 19.7\% \\
\bottomrule
\end{tabular}
\end{center}

\section{Caf\'e Per-Class Analysis}
\label{app:cafe-per-class-analysis}
\suppressfloats[t]

\begin{table}[!ht]
\caption{Official per-class Caf\'e AP on the split-by-place test set.}
\label{tab:cafe-per-class-analysis}
\centering
\small
\setlength{\tabcolsep}{5.0pt}
\begin{tabular}{lcc}
\toprule
Class & AP@1.0 & AP@0.5 \\
\midrule
Queueing & 10.32 & 16.56 \\
Ordering & 3.44 & 21.06 \\
Eating/Drinking & 33.13 & 41.35 \\
Working/Studying & \textbf{57.48} & \textbf{71.35} \\
Fighting & 44.84 & 53.44 \\
Taking selfie & 41.40 & 54.92 \\
\bottomrule
\end{tabular}
\end{table}

\begin{table*}[!ht]
\caption{Diagnostic Caf\'e confusion matrix on split-by-place test. Rows are ground-truth classes and columns are matched predictions at member IoU $\geq0.5$; values are row-normalized percentages.}
\label{tab:cafe-confusion-matrix}
\centering
\small
\setlength{\tabcolsep}{4.0pt}
\begin{tabular}{lccccccc}
\toprule
GT / Pred. & Miss. & Queue. & Order. & Eat/Drink & Work/Study & Fight & Selfie \\
\midrule
Queue. & \textbf{62.4} & 24.1 & 12.4 & 0.0 & 0.0 & 1.2 & 0.0 \\
Order. & \textbf{59.2} & 4.7 & 35.6 & 0.0 & 0.5 & 0.0 & 0.0 \\
Eat/Drink & 19.3 & 0.0 & 0.0 & \textbf{67.7} & 3.6 & 1.2 & 8.2 \\
Work/Study & 15.5 & 0.0 & 0.0 & 1.0 & \textbf{82.5} & 0.7 & 0.3 \\
Fight & 17.7 & 0.0 & 0.0 & 2.4 & 1.6 & \textbf{64.1} & 14.2 \\
Selfie & 16.3 & 0.1 & 0.0 & 1.7 & 1.0 & 6.5 & \textbf{74.4} \\
\bottomrule
\end{tabular}
\end{table*}

\cref{tab:cafe-per-class-analysis} reports official per-class Caf\'e group AP on the split-by-place test set. AGORA is strongest on visually distinctive activities, especially \textit{working/studying}, \textit{taking selfie}, and \textit{fighting}, while the hardest classes are \textit{queueing} and \textit{ordering}.

\cref{tab:cafe-confusion-matrix} provides a diagnostic confusion matrix for failure analysis. For each ground-truth group, we select the predicted group with the highest member IoU and count the predicted class if the IoU is at least 0.5; otherwise the example is marked as missing. The matrix shows that \textit{queueing} and \textit{ordering} failures are mostly missed or incomplete groups, with additional confusion between the two classes. These activities typically involve standing people rather than seated groups around tables, making group formation harder. It also reveals semantically plausible confusions between \textit{eating/drinking} and \textit{taking selfie}, and between \textit{fighting} and \textit{taking selfie}, as both fighting and selfie scenes often include a person raising a hand.

\cref{fig:cafe-failure-cases} illustrates representative failure modes. First, the model can confuse the action class when a salient actor pose resembles another activity, such as predicting \textit{taking selfie} for a \textit{fighting} instance with a raised hand, or predicting \textit{working/studying} for an \textit{eating/drinking} group around a table. The examples also show that detecting actions for people in the background is difficult, especially when the model must find small contextual cues, such as food or a book, to distinguish activities like \textit{eating/drinking} and \textit{working/studying}. Second, group membership can be over-linked or under-linked, adding or missing nearby people when the scene contains several plausible participants. This is especially true for standing activities such as \textit{queueing} and \textit{ordering}, where membership boundaries are hard to define even for humans.

\begin{figure*}[t]
    \centering
    \setlength{\tabcolsep}{1pt}
    \begin{tabular}{@{}cccc@{}}
        \includegraphics[height=0.105\textheight]{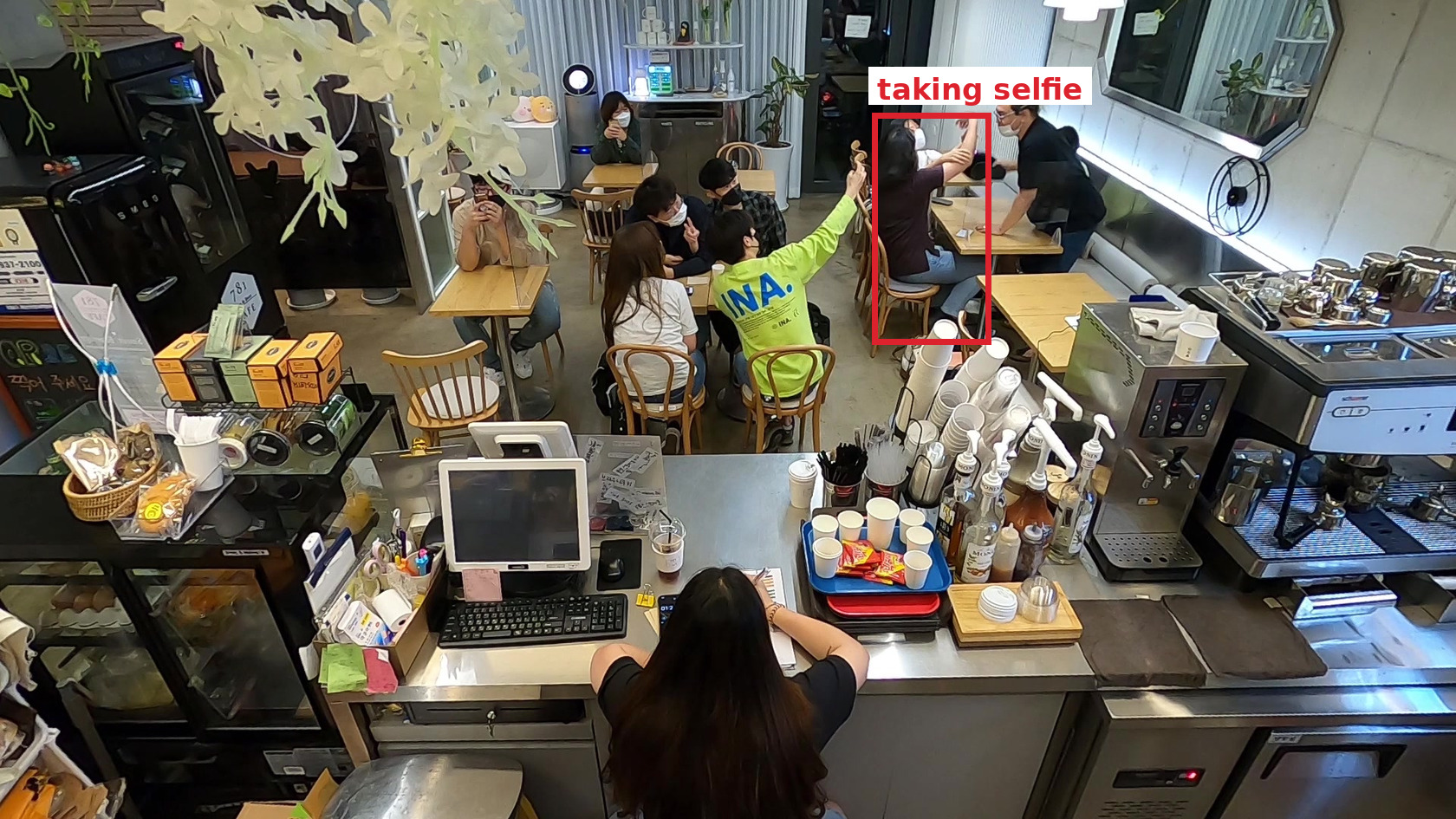} &
        \includegraphics[height=0.105\textheight]{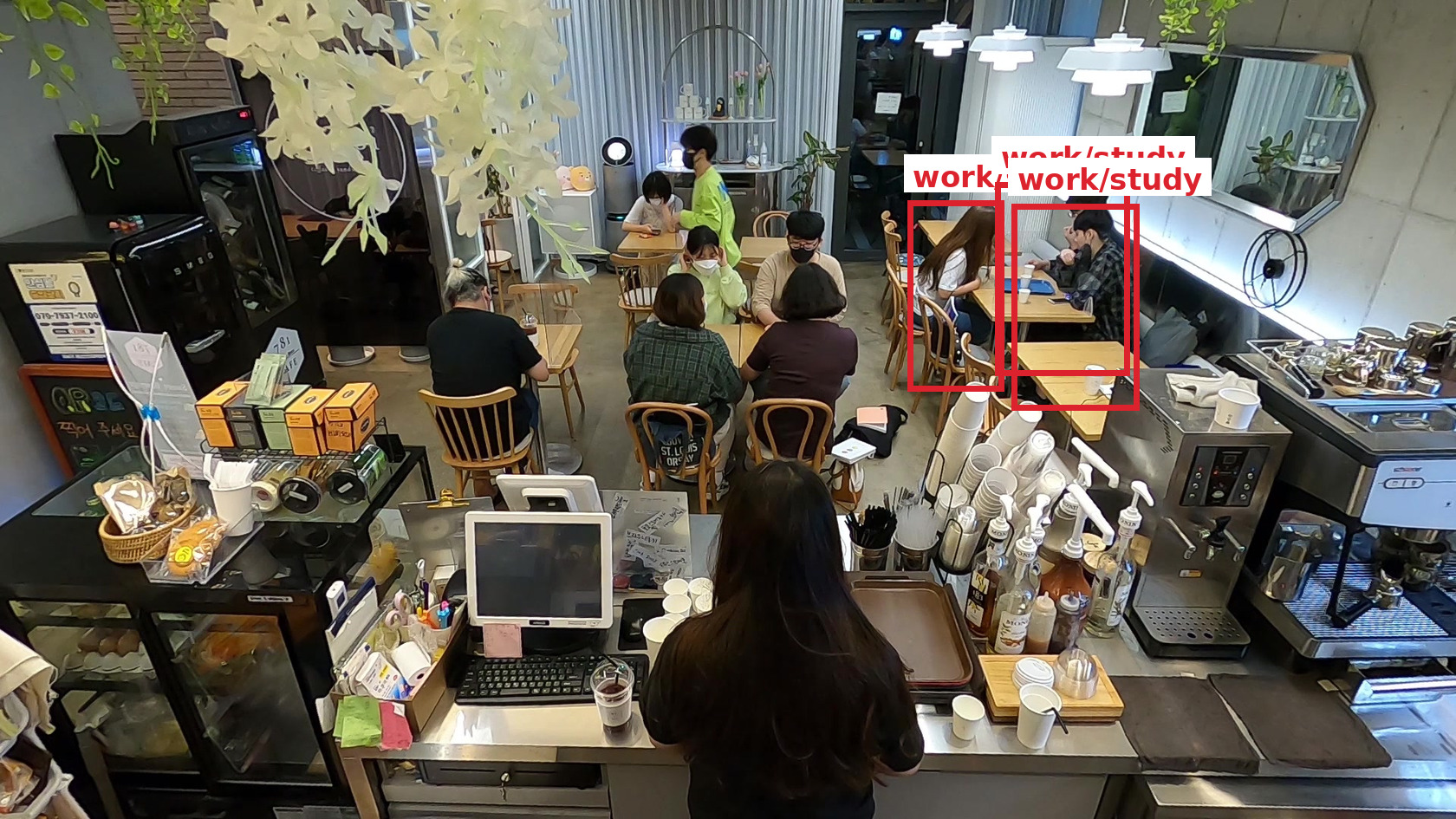} &
        \includegraphics[height=0.105\textheight]{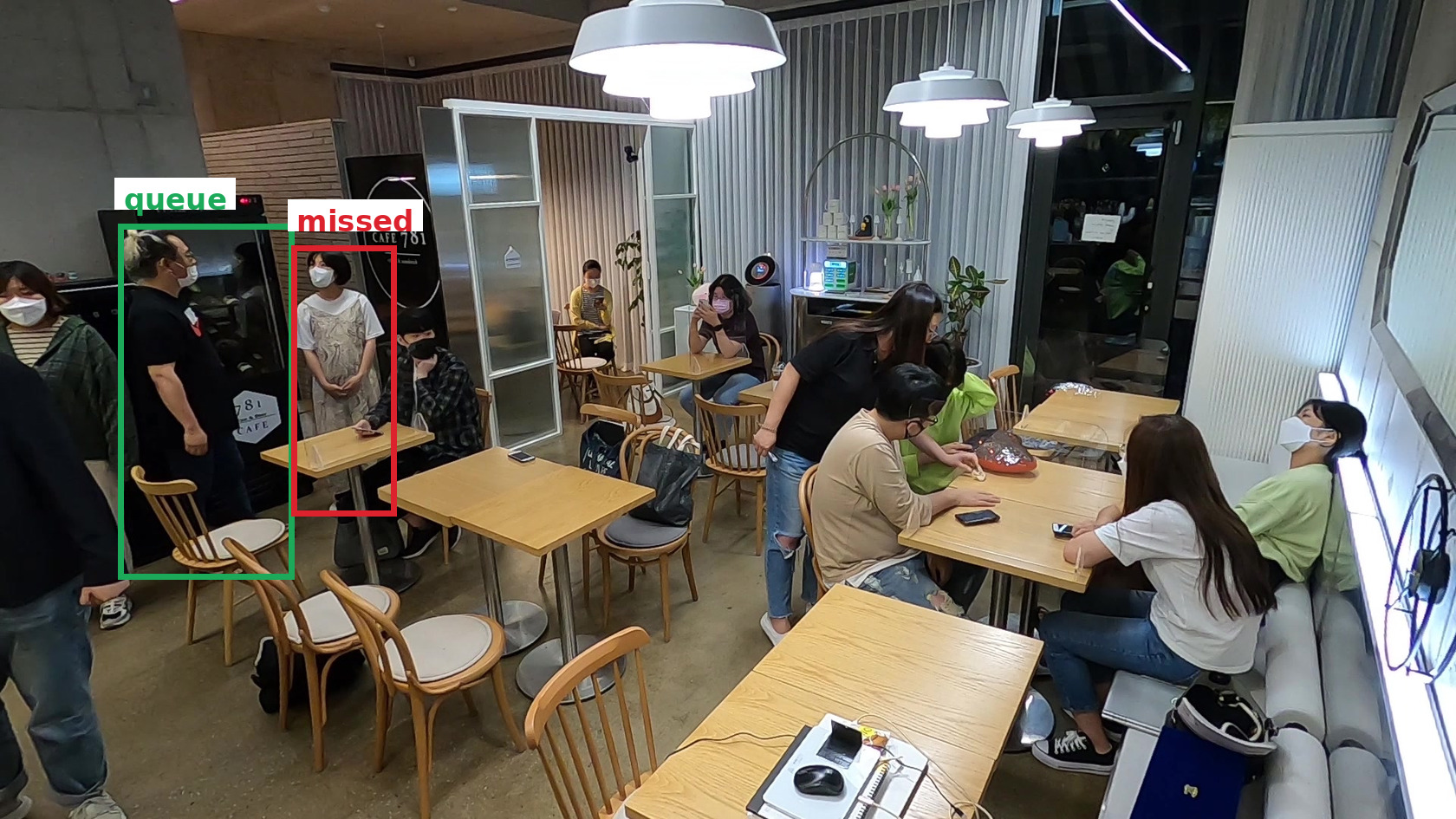} &
        \includegraphics[height=0.105\textheight]{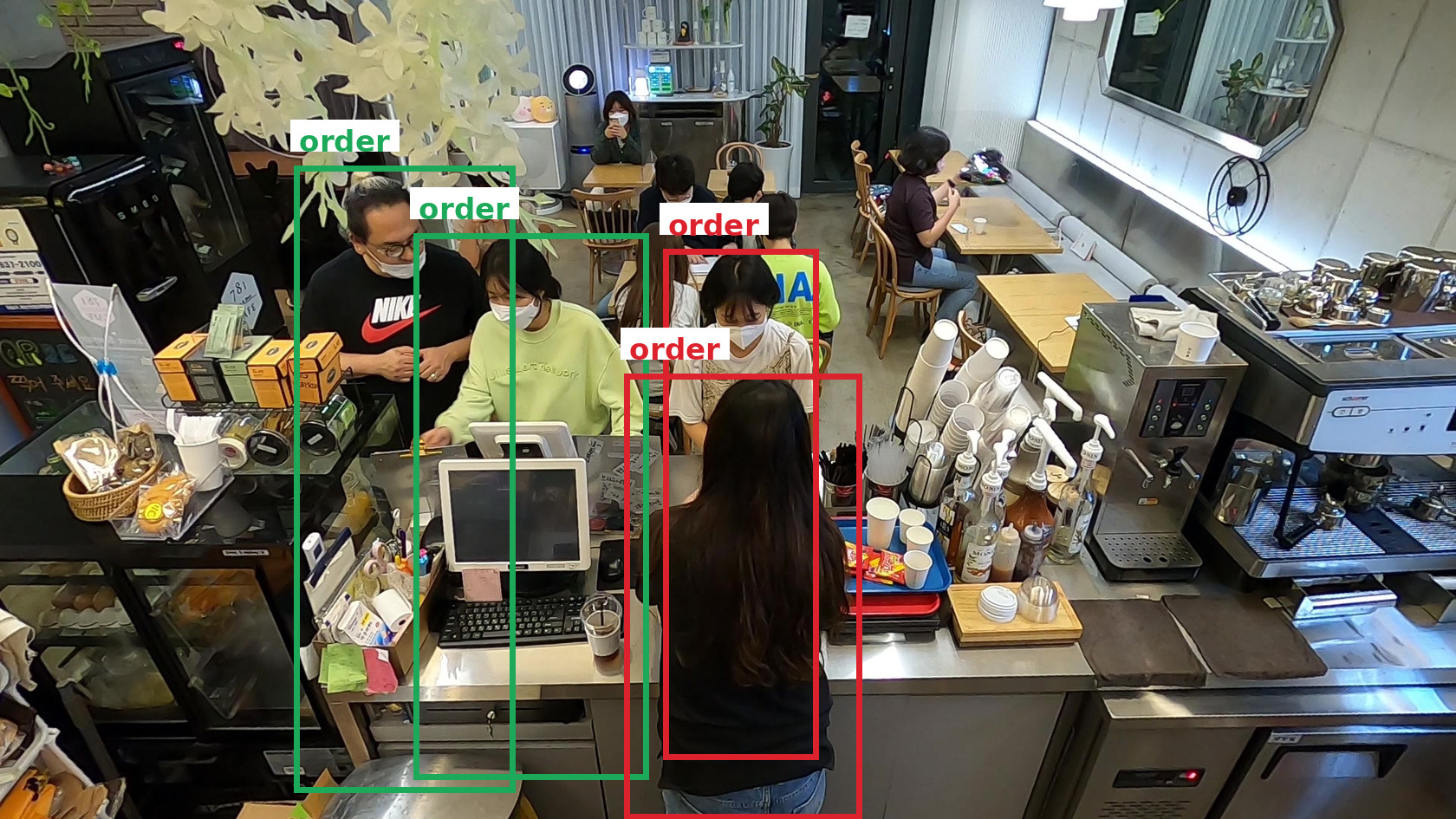} \\
        {\small (a) GT: fighting} &
        {\small (b) GT: eating/drinking} &
        {\small (c) GT: queueing} &
        {\small (d) GT: ordering}
    \end{tabular}
    \caption{Representative Caf\'e failure cases. Red boxes mark incorrect predictions or missed members; green boxes mark correctly retained members.}
    \label{fig:cafe-failure-cases}
\end{figure*}

\section{NVI-DET Class-Wise Recall}
\label{app:nvi-classwise-recall}

\begin{table*}[t]
\caption{Class-wise recall (\%) on NVI-DET test. Recall is averaged over $K=\{25,50,100\}$ and IoU thresholds $\{0.25,0.5,0.75\}$, following the official NVI-DET protocol.}
\label{tab:nvi-classwise-recall}
\centering
\small
\setlength{\tabcolsep}{2.2pt}
\begin{tabular}{lccccccccccc}
\toprule
Method & neutral & anger & smile & surprise & sadness & fear & disgust & wave & point & beckon & palm-out \\
\midrule
NVI-DEHR~\cite{NVIDEHR} & 92.75 & \underline{72.83} & \textbf{94.57} & \underline{82.52} & \underline{78.35} & \underline{74.42} & 70.49 & 64.14 & 73.18 & 16.67 & 11.11 \\
Kim et al.~\cite{PABU} & \underline{93.17} & 72.38 & 92.29 & 82.35 & 76.06 & 66.92 & \textbf{81.24} & \underline{72.22} & \underline{81.59} & \textbf{66.67} & \underline{22.22} \\
\textbf{AGORA} & \textbf{96.08} & \textbf{87.52} & \underline{93.39} & \textbf{86.03} & \textbf{82.01} & \textbf{86.05} & \underline{78.87} & \textbf{90.91} & \textbf{91.59} & \underline{50.00} & \textbf{55.56} \\
\midrule
Method & arm-cross. & leg-cross. & slouch. & arms-ak. & bowing & gaze-av. & mutual-g. & gaze-foll. & hug & handsh. & hit \\
\midrule
NVI-DEHR~\cite{NVIDEHR} & 79.79 & 85.91 & 55.13 & 70.34 & 84.28 & 60.89 & 78.34 & \textbf{83.20} & \textbf{83.73} & 74.28 & \textbf{100.00} \\
Kim et al.~\cite{PABU} & \underline{88.19} & \underline{87.40} & \textbf{88.03} & \underline{87.79} & \underline{88.81} & \textbf{70.56} & \underline{80.67} & \underline{78.91} & \underline{73.74} & \underline{74.68} & \textbf{100.00} \\
\textbf{AGORA} & \textbf{96.33} & \textbf{94.14} & \underline{87.82} & \textbf{91.27} & \textbf{94.48} & \underline{65.42} & \textbf{81.68} & 75.60 & 73.26 & \textbf{84.92} & \textbf{100.00} \\
\bottomrule
\end{tabular}
\end{table*}

\cref{tab:nvi-classwise-recall} follows Kim et al.~\cite{PABU} and reports recall for each NVI-DET class, averaged over the official top-$K$ budgets and IoU thresholds. AGORA reaches the best or tied-best recall on 15 of 22 classes and improves mean class-wise recall to 83.77\%. Gains are clearest for classes with localized actor or body-region evidence, including \textit{wave} (+18.69), \textit{point} (+10.00), \textit{palm-out} (+33.34), \textit{arm-crossing} (+8.14), and \textit{handshake} (+10.24) over the previous best result.

\cref{fig:nvi-failure-actions} shows that the remaining errors mostly involve weak or ambiguous relational cues.
In \cref{fig:nvi-failure-partial}, AGORA recovers one interaction but misses the second annotated relation between different actors.
\Cref{fig:nvi-failure-touch-outdoor,fig:nvi-failure-touch-indoor} show \textit{gaze-aversion} examples where stronger visual evidence from contact dominates the subtler gaze cue and leads to \textit{handshake} predictions, while \cref{fig:nvi-failure-hard-composition} illustrates a crowded composition where attending relations are hard to localize.
For \textit{gaze-following}, \cref{fig:nvi-failure-gaze-mutual-1,fig:nvi-failure-gaze-mutual-2} show plausible \textit{mutual gaze} predictions that do not match the annotated directed following relation.
\Cref{fig:nvi-failure-hug-group} shows a \textit{hug} error driven by wrong group formation, and \cref{fig:nvi-failure-mutual-aversion} shows confusion between \textit{mutual gaze} and \textit{gaze-aversion}.

\begin{figure*}[!b]
    \centering
    \captionsetup[subfigure]{labelformat=parens,labelsep=none}
    \begin{subfigure}[t]{0.245\textwidth}
        \centering
        \includegraphics[width=\linewidth]{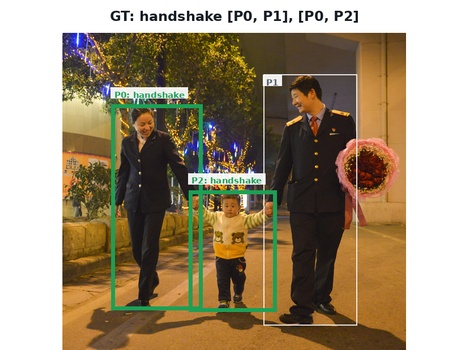}
        \caption{}
        \label{fig:nvi-failure-partial}
    \end{subfigure}\hfill
    \begin{subfigure}[t]{0.245\textwidth}
        \centering
        \includegraphics[width=\linewidth]{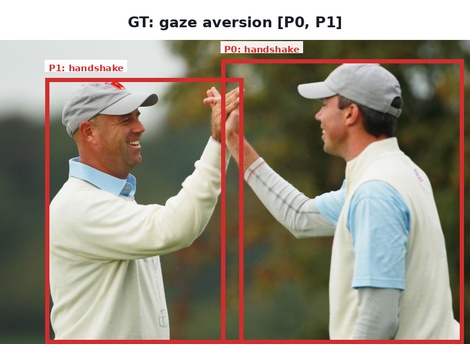}
        \caption{}
        \label{fig:nvi-failure-touch-outdoor}
    \end{subfigure}\hfill
    \begin{subfigure}[t]{0.245\textwidth}
        \centering
        \includegraphics[width=\linewidth]{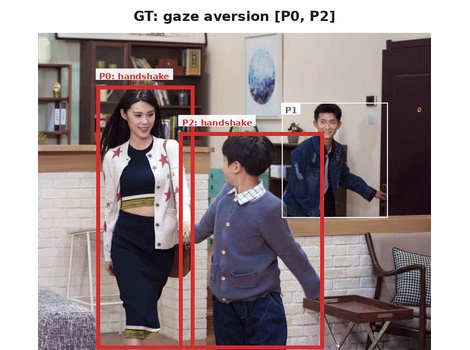}
        \caption{}
        \label{fig:nvi-failure-touch-indoor}
    \end{subfigure}\hfill
    \begin{subfigure}[t]{0.245\textwidth}
        \centering
        \includegraphics[width=\linewidth]{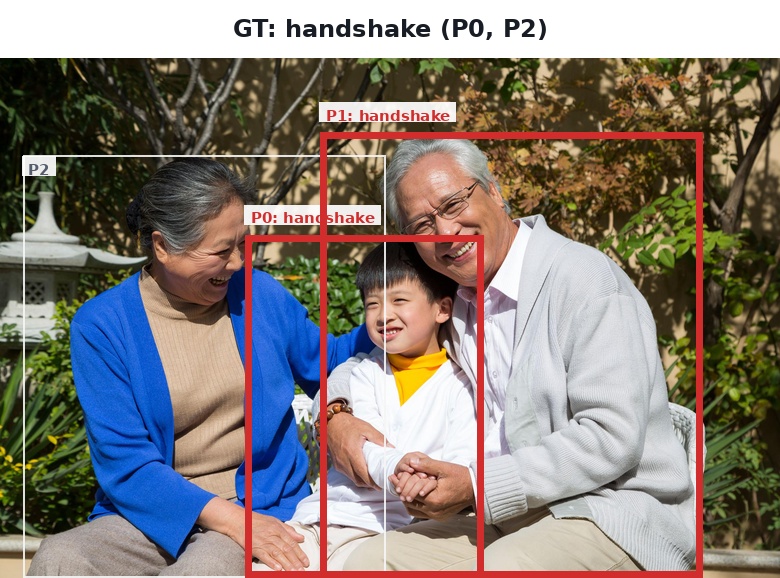}
        \caption{}
        \label{fig:nvi-failure-hard-composition}
    \end{subfigure}

    \vspace{0.35em}

    \begin{subfigure}[t]{0.245\textwidth}
        \centering
        \includegraphics[width=\linewidth]{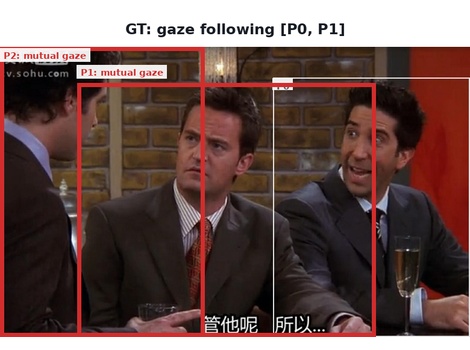}
        \caption{}
        \label{fig:nvi-failure-gaze-mutual-1}
    \end{subfigure}\hfill
    \begin{subfigure}[t]{0.245\textwidth}
        \centering
        \includegraphics[width=\linewidth]{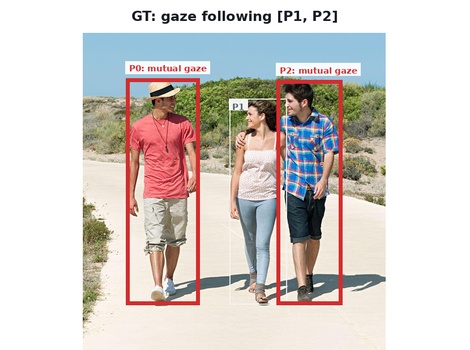}
        \caption{}
        \label{fig:nvi-failure-gaze-mutual-2}
    \end{subfigure}\hfill
    \begin{subfigure}[t]{0.245\textwidth}
        \centering
        \includegraphics[width=\linewidth]{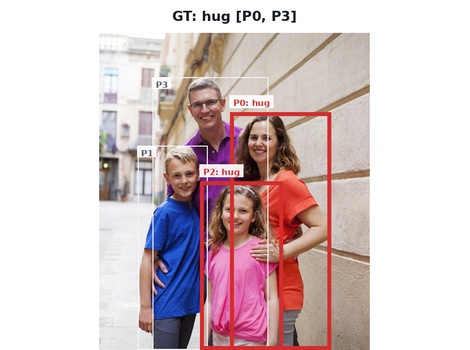}
        \caption{}
        \label{fig:nvi-failure-hug-group}
    \end{subfigure}\hfill
    \begin{subfigure}[t]{0.245\textwidth}
        \centering
        \includegraphics[width=\linewidth]{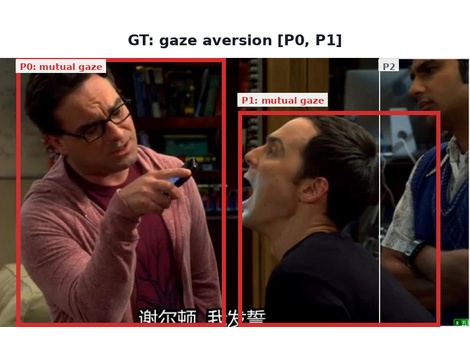}
        \caption{}
        \label{fig:nvi-failure-mutual-aversion}
    \end{subfigure}
    \caption{Representative NVI-DET failure cases for lower-recall classes. Green boxes denote correct recovered predictions and red boxes denote incorrect predictions.}
    \label{fig:nvi-failure-actions}
\end{figure*}

\fi

\end{document}